\documentclass[11pt,letterpaper]{article}
\usepackage[margin=1in]{geometry}
\usepackage[T1]{fontenc}
\usepackage[utf8]{inputenc}
\usepackage{helvet}

\usepackage{amsmath,amssymb}
\usepackage{graphicx,booktabs,tabularx,array,caption,enumitem}
\usepackage{cite}
\usepackage[hidelinks]{hyperref}
\hypersetup{pdftitle={Preference-Based Food Recommendation Under Phenylketonuria Dietary Limits: An Offline Evaluation with Portion-Level Feasibility Checks},pdfauthor={Malihe Aliasgari, Mardhiat Ajetunmobi, Yousef Nejatbakhsh, Roya Nejatbakhsh}}
\begin{document}
\begin{center}
{\LARGE\bfseries Preference-Based Food Recommendation Under Phenylketonuria Dietary Limits: An Offline Evaluation with Portion-Level Feasibility Checks\par}
\vspace{10pt}
{\normalsize Malihe Aliasgari\textsuperscript{1,2}, Mardhiat Ajetunmobi\textsuperscript{1}, Yousef Nejatbakhsh\textsuperscript{3}, Roya Nejatbakhsh\textsuperscript{4}\par}
\vspace{4pt}
{\small
\textsuperscript{1}School of Integrative Science and Technology, Kean University, Union, NJ 07083, USA\par
\textsuperscript{2}Department of Mathematical Sciences, Kean University, Union, NJ 07083, USA\par
\textsuperscript{3}Department of Statistics, Rutgers University, Hill Center, 110 Frelinghuysen Rd, Piscataway, NJ 08854, USA\par
\textsuperscript{4}Faculty of Veterinary Medicine, University of Tehran, Tehran, Iran\par
Corresponding author: Malihe Aliasgari (\href{mailto:malihe.aliasgari@kean.edu}{malihe.aliasgari@kean.edu})\par
}
\end{center}
\section*{Abstract}

\textbf{Purpose:} Food recommenders for phenylketonuria (PKU) must match personal taste while respecting strict limits on phenylalanine (PHE) and protein. We compare preference models on a PKU-adapted dish catalog and examine a per-meal portion check once the nutrient data are verified.

\textbf{Methods:} Volunteers from a university community rated dishes from a 638-dish, ten-cuisine catalog; 3,193 ratings from 102 eligible users were analyzed. Collaborative filtering (CF), TF-IDF content-based filtering (CBF), an adaptive hybrid, and popularity and random baselines were compared with and without a cuisine filter, using a per-user 80/20 split, five-fold cross-validation and paired t-tests. Dish PHE, protein and energy were computed from ingredient weights, and a deterministic check asked whether a 30--500 g portion keeps one meal within one third of the age- and sex-specific daily intakes of a published PKU protocol.

\textbf{Results:} Cuisine-filtered CF and hybrid models had the highest F1@10 (13.0\% and 12.8\%; random 0.5\%) and did not differ (p=0.854); the hybrid did not beat cuisine-filtered popularity (p=0.120). Cuisine filtering improved CBF by 5.3 percentage points (p\textless{}0.001). Auditing the nutrient table revealed USDA phenylalanine values, reported in grams, stored as milligrams, and low-protein products matched to regular foods. After correction, 98--99\% of dishes had a feasible portion for every profile, compared with 54--57\% before.

\textbf{Conclusion:} Personalized models ranked liked dishes far above chance, but the hybrid added no accuracy. In a PKU-adapted catalog, per-meal feasibility rarely excludes a dish; portion size and daily totals carry the safety burden, and nutrient data need unit-level checks.

\textbf{Keywords:} Recommender systems; Collaborative filtering; Content-based filtering; Food recommendation; Phenylketonuria; Nutrient data quality

\section{Introduction}

Recommender systems usually optimize one objective: how likely a user is to like an item. In health applications, some requirements are fixed limits rather than preferences, and a recommender has to respect them however well an item matches a user's taste. Dietary management of phenylketonuria (PKU) is a clear example: intake of the amino acid phenylalanine (PHE) must stay within an individual range, while long-term adherence depends on foods that people actually want to eat. This paper studies a food recommender for this setting. It compares standard preference models offline and examines a simple, transparent check of whether a recommended dish can be served in a portion that fits one meal's share of the daily limits.

Phenylketonuria is a rare autosomal recessive inborn error of metabolism caused most commonly by pathogenic variants in the PAH gene, which reduce the activity of phenylalanine hydroxylase and lead to the accumulation of PHE in blood and brain \cite{ref1,ref2}. If not properly managed, chronically elevated PHE levels exert toxic effects on the central nervous system and may result in intellectual disability, impaired executive function, seizures, motor abnormalities, and long-term neuropsychiatric complications \cite{ref3}. Newborn screening and dietary therapy have transformed PKU into a manageable chronic condition, so that individuals diagnosed early and treated consistently can achieve near-normal cognitive development \cite{ref4}. These outcomes depend on lifelong adherence to dietary therapy.

Dietary management in PKU differs fundamentally from general nutrition guidance. Treatment restricts PHE intake by limiting natural protein, relies on PHE-free or low-PHE medical formulas to meet protein requirements, and requires careful selection and portioning of permitted foods \cite{ref5}. Daily management involves continuous calculation of PHE intake, tracking of protein equivalents, and monitoring of energy intake to ensure adequate nutrition while preventing both excessive PHE exposure and catabolic states. This makes dietary decision-making in PKU clinically sensitive and cognitively demanding.

The burden extends to families and caregivers. Parents of infants with PKU must make rapid feeding adjustments after diagnosis, often under emotional stress and strict clinical supervision. As children grow older, dietary management has to fit school, social activities and family meals, where low-PHE options are limited, and adolescents and adults often find adherence harder as they navigate independence, social eating and cultural norms \cite{ref6,ref7}. Digital tools for PKU care, such as food composition databases, nutrient calculators and diet diaries, reduce the burden of manual calculation \cite{ref8,ref9}, but users still search databases, calculate portions and interpret nutrient values themselves, and these tools do not adapt to individual food preferences.

\subsection{Background: recommender systems in nutrition and health}

Recommender systems are well established in e-commerce, media streaming and online content \cite{ref10}. In the food domain, recommendation techniques have been applied to recipe discovery, meal planning and personalized dietary guidance. Content-based filtering (CBF) uses item attributes such as ingredients or nutrient composition to recommend foods similar to those a user liked before \cite{ref11,ref12}, while collaborative filtering (CF) infers preferences from similarities in rating patterns across users \cite{ref10,ref13}. Hybrid systems combine the two to offset their individual weaknesses.

Health-aware food recommenders add nutritional scoring or bias recommendations toward healthier options \cite{ref14,ref15,ref16}. These approaches typically treat health as an objective that can be traded against preference. For example, Rostami et al. \cite{ref15} combined collaborative filtering, ingredient-based similarity and a nutrition-aware score with graph-based clustering. Such designs suit general wellness, but in metabolic disorders such as PKU the PHE limits cannot be relaxed without medical risk \cite{ref3,ref7}, so recommendations also have to be checked against individual limits on PHE, protein and energy. Relatively few recommenders target rare metabolic disorders such as PKU.

\subsection{Prior work and motivation}

This study builds on our earlier work \cite{ref17}, which introduced a food recommender for PKU using collaborative and content-based filtering and showed that user food preferences can be learned within PKU-compatible dietary choices. That work evaluated the two methods separately in a smaller setting.

The present study extends it in four ways: (i) it adds a hybrid model whose weights depend on how many ratings a user has, and a cuisine filter; (ii) it evaluates top-10 recommendation on a larger cohort and a 638-dish catalog, with cross-validation and user-level significance tests; (iii) it adds a deterministic per-meal portion check based on the daily intakes recommended for each age and sex in a published PKU protocol \cite{ref18}; and (iv) it audits and corrects the nutrient table behind that check. The individual techniques are established; the contribution is a careful empirical account of how they behave together in this domain. A direct quantitative comparison with the earlier system \cite{ref17} was not part of this study.

\subsection{Contributions}

The main contributions are:

\begin{enumerate}[label=(\arabic*)]
\item An offline comparison of CF, TF-IDF content-based filtering, a hybrid, and popularity and random baselines, each with and without a cuisine filter, on 3,193 ratings from 102 users, with five-fold cross-validation and paired tests.

\item A transparent per-meal portion check that uses the daily PHE, protein and energy intakes recommended for each age band and sex, applied to every dish for every band.

\item An audit of the dish nutrient table that identifies two systematic errors, namely PHE values imported from USDA FoodData Central in the wrong unit and free-text matching of low-protein products to regular foods, quantifies their effect on portion feasibility, and releases corrected data and code.

\item Illustrative daily plans from a rule-based meal planner, reviewed by a PKU clinical specialist.\end{enumerate}

The study does not involve people with PKU and makes no clinical claims. Section 2 describes the data, models and checks, Section 3 the results, Section 4 the implications and limitations, and Section 5 concludes.

\section{Methods}

Figure 1 summarizes the pipeline. Preference models score candidate dishes from users' ratings, while the nutrient table and the portion check work on dishes and on the daily limits for a given age and sex. In the evaluated pipeline, the portion check was applied after ranking and, in Section 3.5, to the whole catalog; it was not used as a filter before ranking.

\begin{center}
\begin{minipage}{\linewidth}
\centering
\includegraphics[width=.89\linewidth]{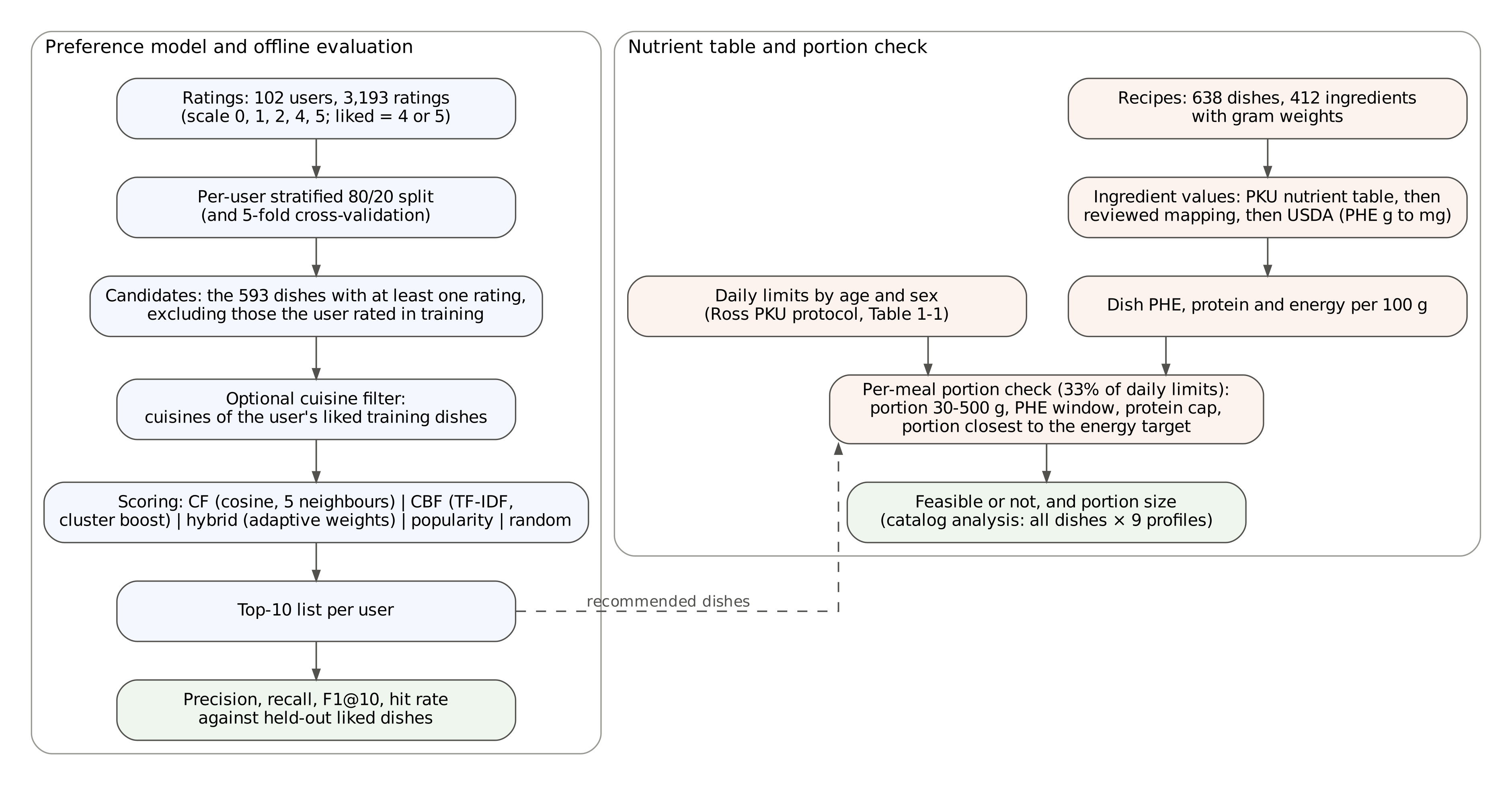}
\captionof{figure}{Pipeline as evaluated. Left: preference models and offline evaluation. Right: dish nutrient table and per-meal portion check, applied to recommended dishes after ranking and, in Section 3.5, to every dish for each age and sex band. CF, collaborative filtering; CBF, content-based filtering; PHE, phenylalanine.}\label{fig:1}
\end{minipage}
\end{center}

\subsection{Dish catalog and nutrient table}

The catalog contains 638 dishes from ten cuisines (African, Central European, Chinese, Eastern European, Indian, Italian, Japanese, Mediterranean, Mexican and Scottish-Irish). The recipes are adapted to a low-protein diet, for example by using low-protein flour, rice and pasta, and each lists its ingredients with gram weights (412 distinct ingredient names). A dish's PHE, protein and energy per 100 g are the sums over its ingredients, weighted by gram amounts, divided by the total recipe weight.

Ingredient values come from the project's PKU nutrient table, which compiles serving-list values from the Ross PKU protocol \cite{ref18} and adds entries for low-protein products and cuisine-specific ingredients. Each recipe ingredient was resolved by the first rule that applies: (1) a reviewed mapping for name variants (plurals, preparation words, spelling), for ingredients that need a proxy, and for four table entries with data-entry errors; (2) an exact name match in the PKU table; (3) zero for water and salt; otherwise (4) missing. Nineteen ingredients without a suitable table entry use a reviewed USDA FoodData Central record \cite{ref19}. FoodData Central reports amino acids in grams per 100 g, and these values are converted to milligrams. A PHE value of zero with positive protein, or below 10 mg per gram of protein when protein is at least 1 g per 100 g, is treated as implausible: another entry with the same name is used if one exists, and otherwise PHE is estimated at 50 mg per gram of protein, the conventional approximation for natural protein \cite{ref3}. When a name has several plausible entries, the one with the most PHE is used. A missing ingredient adds no nutrients but its weight is kept, and the dish is flagged as partial. Section 3.4 reports the errors this procedure corrects in the table used originally.

\subsection{Daily limits and per-meal portion check}

Daily limits come from Table 1-1 of the Ross protocol \cite{ref18}, which gives recommended daily intakes of PHE (as a range), protein and energy for age bands from one year, with separate values for females and males from 11 years (the values are listed in Section 3.5). The protocol lists protein as a minimum. Because most protein in a PKU diet comes from PHE-free medical formula and the natural protein in food carries PHE, the check uses a meal's share of this value as a ceiling on protein from food.

One meal is taken to supply a share $m=0.33$ of the daily limits. For a dish with $\varphi$ mg PHE, $\pi$ g protein and $\varepsilon$ kcal per gram, and daily limits $\mathrm{PHE}_{\min}$, $\mathrm{PHE}_{\max}$ (mg), $P$ (g protein) and $E$ (kcal), the admissible portion range in grams is
\begin{equation}
g_{\min}=\max\left(30,\frac{0.5\,m\,\mathrm{PHE}_{\min}}{\varphi}\right),\qquad
g_{\max}=\min\left(500,\frac{m\,\mathrm{PHE}_{\max}}{\varphi},\frac{mP}{\pi}\right)
\end{equation}
A dish is feasible for a profile when $g_{\min}\leq g_{\max}$. The suggested portion is the portion that meets the meal's energy target, clipped to this range:
\begin{equation}
\hat{g}=\min\left(\max\left(\frac{mE}{\varepsilon},g_{\min}\right),g_{\max}\right)
\end{equation}
The factor 0.5 halves the per-meal PHE minimum, leaving the rest of the daily minimum to other foods and formula. Energy sets the portion but does not affect feasibility. The bound checks allow a relative tolerance of $10^{-9}$ for floating-point rounding (Section 3.4). Each participant was assigned the limits for their self-reported age and sex, as if they had PKU. The participants did not have PKU, so these limits are hypothetical.

\subsection{Preference models}
\textit{Collaborative filtering.} Ratings from the training split form a user-by-dish matrix with missing entries set to zero. User similarity is the cosine of the rating vectors,
\begin{equation}
\operatorname{sim}(u,v)=\frac{\mathbf{r}_u\cdot\mathbf{r}_v}{\lVert\mathbf{r}_u\rVert\,\lVert\mathbf{r}_v\rVert}
\end{equation}
and a dish is scored from the liked ratings (4 or 5) of the five most similar other users, $N(u)$:
\begin{equation}
s_{\mathrm{CF}}(u,i)=\sum_{v\in N(u):\, r_{vi}\geq4}\operatorname{sim}(u,v)\,r_{vi}
\end{equation}
\textit{Content-based filtering.} Each dish is represented by a TF-IDF vector $\mathbf{x}_i$ of its ingredient list \cite{ref20}. Let $L_u$ be the dishes user $u$ liked in training and $n_i(u)$ the number of them with positive cosine similarity to dish $i$. The score is the mean of these similarities, multiplied by a boost $b_i(u)=1.2$ when dish $i$ belongs to the same ingredient cluster as a dish in $L_u$ (otherwise $b_i(u)=1$):
\begin{equation}
s_{\mathrm{CBF}}(u,i)=b_i(u)\,\frac{1}{n_i(u)}\sum_{j\in L_u}\cos(\mathbf{x}_i,\mathbf{x}_j)
\end{equation}

Dishes that share no ingredient term with any liked dish are not scored. Clusters come from agglomerative clustering of the TF-IDF vectors with cosine distance and average linkage. The number of clusters was chosen by silhouette score among 10 to 50 in steps of 5; the selected solution has 50 clusters (silhouette 0.224, mean size 12.8 dishes, 76.5\% cuisine purity).

\textit{Hybrid.} The hybrid takes the top 20 dishes from CF and from CBF, divides each list's scores by that list's maximum, and combines them; a dish missing from one list scores zero for that part:
\begin{equation}
s_{\mathrm{H}}(u,i)=\alpha_u\frac{s_{\mathrm{CBF}}(u,i)}{\max_k s_{\mathrm{CBF}}(u,k)}
+(1-\alpha_u)\frac{s_{\mathrm{CF}}(u,i)}{\max_k s_{\mathrm{CF}}(u,k)}
\end{equation}
The CBF weight $\alpha_u$ is 0.6 for users with fewer than 20 training ratings, 0.4 for 20--49 and 0.3 for 50 or more, so content similarity counts more for users with fewer ratings.

\textit{Baselines.} Popularity ranks dishes by their mean training rating among dishes with at least two training ratings. Random draws ten candidates uniformly.

\subsection{Cuisine filter}

In the cuisine-filtered setting, a user's candidates are restricted to the cuisines in which the user liked at least one training dish; these cuisines are recomputed from the training data in every split and fold. The cross-cuisine setting has no restriction. The random baseline is not filtered.

\subsection{Participants and ratings}

Volunteers were recruited by convenience sampling on a university campus and in the surrounding community. They were not recruited as people with PKU, and the form did not ask about health conditions. An online form asked for preferred cuisines and then showed dishes mainly from those cuisines, each rated with a slider from 0 to 5 that started at 3. In the final version of the form, 0 meant no opinion or not sure, 1 strongly dislike, 2 dislike, 3 neutral, 4 like and 5 strongly like; an earlier version labelled only the ends of the scale (0, never tried it; 5, loved it). The form collected 4,707 ratings. For the primary analysis, ratings of 4 and 5 were coded as positive (liked), ratings of 0--2 as non-positive, and ratings of 3 were excluded. Because a rating of 0 indicated ``no opinion/not sure'' in the final form and ``never tried'' in an earlier form, it was not interpreted as an explicit expression of dislike. Users with at least 10 rated dishes, at least three of them liked, were retained: 102 users, whose 3,193 liked or not-liked ratings form the evaluation data. The form also showed each participant a PHE tolerance value generated at random for their age, as an illustration; it was not used in the analysis.

\subsection{Evaluation protocol}

Each user's liked and not-liked ratings were split 80/20 separately (fixed seed), giving 2,485 training and 708 test ratings. Candidates for a user were the 593 dishes with at least one rating in the data set, excluding dishes the user rated in training. Because this candidate set was built from training and test ratings together, the 45 dishes that nobody rated were never recommended; they could not be hits, so the restriction raises absolute precision slightly for every model, including random.

For each user, the top-10 list was compared with the user's liked test dishes, giving Precision@10, Recall@10, F1@10 and hit rate (at least one liked test dish in the list), averaged over users \cite{ref21}. Robustness was checked with five-fold cross-validation within users, stratified by liked and not-liked ratings. Models were compared with two-sided paired t-tests on per-user F1@10, with Cohen's d (pooled standard deviation) as effect size. Table 4 reports uncorrected p-values and, for its eight comparisons together, Bonferroni-adjusted p-values. All models used ten-item lists and the adaptive hybrid weights described above. An exploratory grid over list lengths (5, 10, 15, 20) and fixed hybrid weights (0.3 to 0.7) was run on the same held-out split; because it used the test data, its results are reported as descriptive only.

The portion check (Section 2.2) was applied to all 638 dishes for each of the nine age and sex bands of the protocol, using both the corrected nutrient table and the table used originally. The preference models use only ratings and ingredient lists, so the nutrient corrections do not affect the accuracy results.

\subsection{Meal planner and illustrative cases}

The prototype also includes a rule-based meal planner (Figure 2). It builds daily plans by age group: medical formula with human milk or regular infant formula for infants up to six months, complementary foods from six to twelve months, and meals with medical formula from one year. The planner computes dish nutrients from the PKU nutrient table with its own ingredient search and reports daily PHE, protein and energy totals against the profile's limits. Four plans for illustrative profiles are reported in Section 3.6.

\begin{center}
\begin{minipage}{\linewidth}
\centering
\includegraphics[width=.80\linewidth]{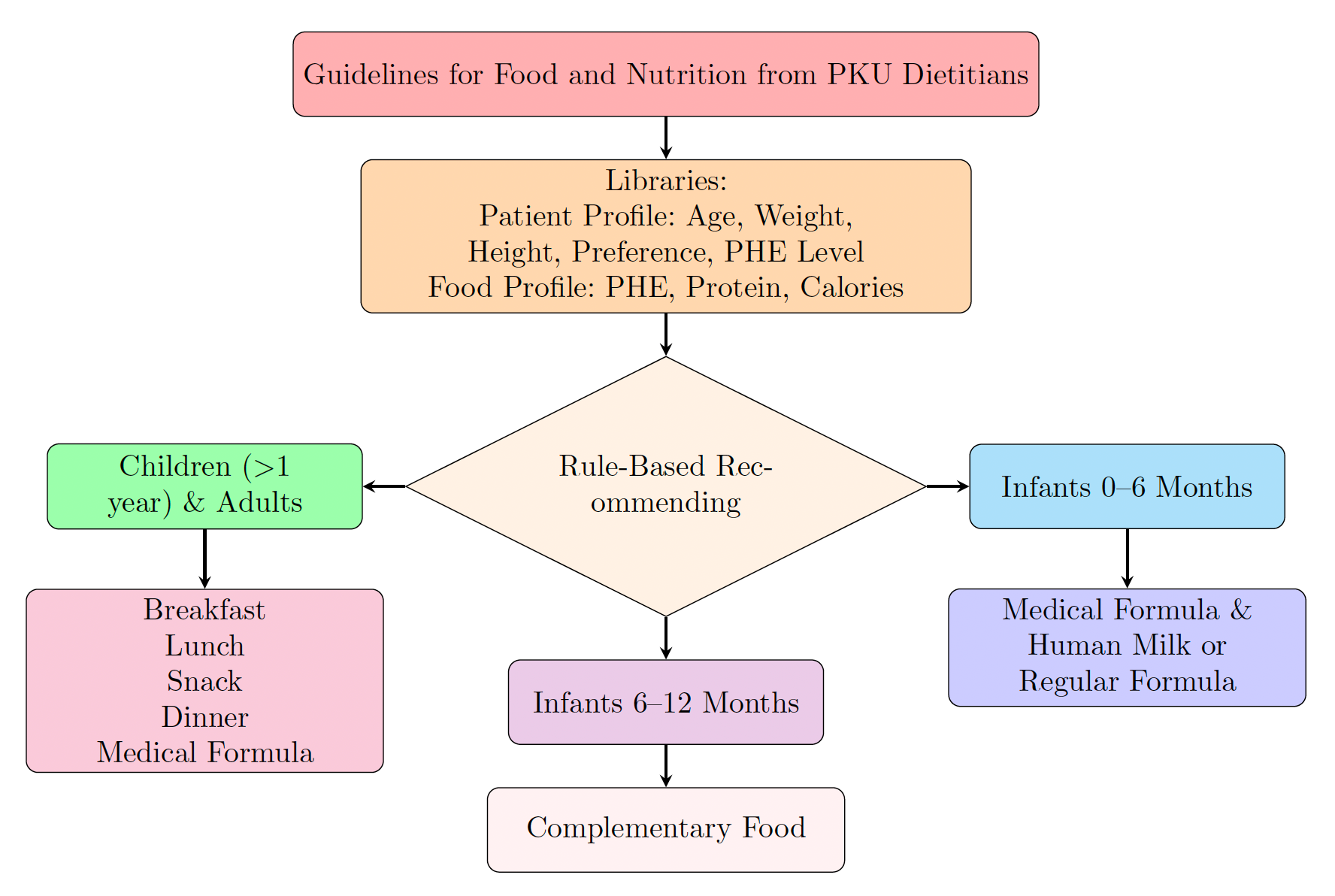}
\captionof{figure}{Rule-based meal planner used for the illustrative plans. The planner takes a profile (age, weight, height, preferences, PHE level) and a food table (PHE, protein, energy) and builds plans by age group: medical formula with human milk or regular infant formula for infants 0--6 months, complementary foods for infants 6--12 months, and breakfast, lunch, snack, dinner and medical formula from one year.}\label{fig:2}
\end{minipage}
\end{center}

\subsection{Ethics and consent}

Before rating, participants agreed to an on-screen consent page. It described the purpose of the study, listed height, weight, age, gender and food ratings as the data collected, and stated that participation was voluntary and that personal identifiers would not be shared externally; the final version also asked for consent to the use of anonymized data for scientific purposes. The next page required a name and an email address, which the consent page did not mention, together with age, sex, height and weight. Names and email addresses were used only to link each participant's ratings during data preparation and were not analyzed; age and sex were used to look up hypothetical daily limits. Participants were aged over 18.

\section{Results}

\subsection{Data set}

Table 1 summarizes the data. The 102 eligible users had 3,193 liked or not-liked ratings (mean 31.3 per user), and the test split contained 351 liked dishes, 3.4 per user. With the corrected nutrient table, 634 of the 638 dishes (99.4\%) have complete nutrient data.

\begin{center}
\begin{minipage}{\linewidth}
\captionof{table}{Data set statistics.}\label{tab:1}
\small
\setlength{\tabcolsep}{5pt}
\renewcommand{\arraystretch}{1.16}
\begin{tabularx}{\linewidth}{@{}Xr@{}}
\toprule
\textbf{Characteristic} & \textbf{Value} \\
\midrule
Dishes (ten cuisines) & 638 \\
Distinct ingredient names & 412 \\
Dishes with complete nutrient data (corrected table) & 634 (99.4\%) \\
Ratings collected & 4,707 \\
Users retained ($\geq$10 ratings, $\geq$3 liked dishes) & 102 \\
Ratings analyzed (0--2 or 4--5) & 3,193 \\
Training / test ratings & 2,485 / 708 \\
Dishes with at least one rating & 593 \\
Mean analyzed ratings per user & 31.3 \\
Liked dishes in the test split (per user) & 351 (3.4) \\
\bottomrule
\end{tabularx}
\end{minipage}
\end{center}

\subsection{Preference accuracy}

Table 2 reports top-10 accuracy on the 80/20 split. Cuisine-filtered CF had the highest F1@10 (13.0\%), followed by the cuisine-filtered hybrid (12.8\%), which had the highest recall (30.3\%) and hit rate (52.0\%). The random baseline reached 0.5\%. Every personalized model ranked liked dishes far above chance, and every model family scored higher with the cuisine filter than without it. Without the filter, the popularity baseline did no better than random (0.5\%): the dishes rated highly by others came mostly from cuisines a user had not chosen and had therefore not rated (Section 4.3).

\begin{center}
\begin{minipage}{\linewidth}
\captionof{table}{Top-10 accuracy on the 80/20 split (\%, mean over 102 users).}\label{tab:2}
\small
\setlength{\tabcolsep}{5pt}
\renewcommand{\arraystretch}{1.16}
\begin{tabularx}{\linewidth}{@{}Xcrrrr@{}}
\toprule
\textbf{Model} & \textbf{Cuisine filter} & \textbf{F1@10} & \textbf{Precision@10} & \textbf{Recall@10} & \textbf{Hit rate} \\
\midrule
Collaborative & Yes & 13.0 & 9.5 & 27.3 & 50.0 \\
Hybrid & Yes & 12.8 & 8.9 & 30.3 & 52.0 \\
Collaborative & No & 11.7 & 8.2 & 27.7 & 51.0 \\
Content-based & Yes & 11.0 & 7.4 & 27.4 & 50.0 \\
Popularity & Yes & 10.5 & 6.9 & 28.1 & 49.0 \\
Hybrid & No & 9.9 & 6.9 & 25.3 & 48.0 \\
Content-based & No & 5.8 & 3.8 & 14.3 & 35.3 \\
Popularity & No & 0.5 & 0.4 & 1.1 & 3.9 \\
Random & No & 0.5 & 0.5 & 0.7 & 3.9 \\
\bottomrule
\end{tabularx}
\end{minipage}
\end{center}

Five-fold cross-validation (Table 3, Figure 3) gave the same two leading models, cuisine-filtered CF (F1@10 14.8 $\pm$ 1.5\%) and hybrid (13.7 $\pm$ 1.5\%), with fold-to-fold standard deviations of 1.5 points or less. The middle of the ranking was less stable: cuisine-filtered popularity (9.9\%) scored slightly above cuisine-filtered CBF (9.7\%), the reverse of the 80/20 split.

\begin{center}
\begin{minipage}{\linewidth}
\captionof{table}{Five-fold cross-validation (\%, mean $\pm$ standard deviation across folds).}\label{tab:3}
\small
\setlength{\tabcolsep}{5pt}
\renewcommand{\arraystretch}{1.16}
\begin{tabularx}{\linewidth}{@{}Xcrrrr@{}}
\toprule
\textbf{Model} & \textbf{Cuisine filter} & \textbf{F1@10} & \textbf{Precision@10} & \textbf{Recall@10} & \textbf{Hit rate} \\
\midrule
Collaborative & Yes & 14.8 $\pm$ 1.5 & 11.1 $\pm$ 1.2 & 30.0 $\pm$ 3.2 & 53.9 $\pm$ 5.6 \\
Hybrid & Yes & 13.7 $\pm$ 1.5 & 9.5 $\pm$ 1.1 & 32.7 $\pm$ 4.0 & 56.3 $\pm$ 7.4 \\
Collaborative & No & 13.1 $\pm$ 1.4 & 9.5 $\pm$ 1.1 & 29.1 $\pm$ 3.4 & 52.0 $\pm$ 5.7 \\
Hybrid & No & 10.3 $\pm$ 1.2 & 7.2 $\pm$ 0.9 & 26.0 $\pm$ 3.4 & 49.8 $\pm$ 5.5 \\
Popularity & Yes & 9.9 $\pm$ 1.0 & 6.6 $\pm$ 0.6 & 26.0 $\pm$ 3.8 & 43.9 $\pm$ 5.4 \\
Content-based & Yes & 9.7 $\pm$ 0.7 & 6.4 $\pm$ 0.5 & 24.7 $\pm$ 2.0 & 42.2 $\pm$ 3.2 \\
Content-based & No & 4.7 $\pm$ 0.5 & 3.1 $\pm$ 0.4 & 12.3 $\pm$ 1.7 & 27.6 $\pm$ 3.9 \\
Random & No & 0.8 $\pm$ 0.2 & 0.6 $\pm$ 0.1 & 1.9 $\pm$ 0.6 & 5.9 $\pm$ 0.9 \\
Popularity & No & 0.6 $\pm$ 0.2 & 0.5 $\pm$ 0.2 & 1.1 $\pm$ 0.6 & 4.5 $\pm$ 1.3 \\
\bottomrule
\end{tabularx}
\end{minipage}
\end{center}

\begin{center}
\begin{minipage}{\linewidth}
\centering
\includegraphics[width=.89\linewidth]{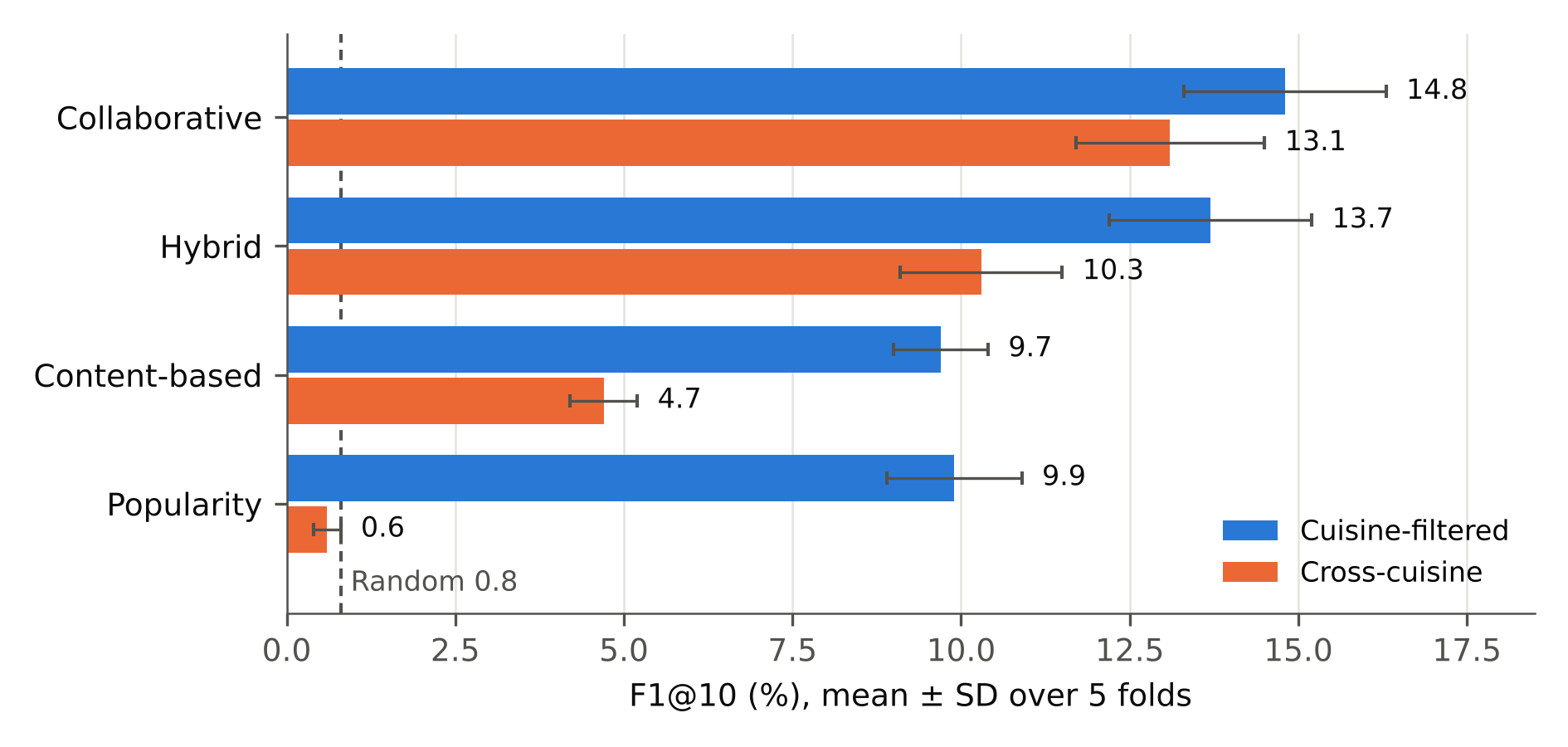}
\captionof{figure}{F1@10 by model family with and without the cuisine filter, five-fold cross-validation (mean $\pm$ standard deviation across folds). The dashed line marks the random baseline.}\label{fig:3}
\end{minipage}
\end{center}

\subsection{Statistical comparisons and component contributions}

Table 4 lists the paired comparisons on F1@10. CF and the hybrid could not be distinguished ($-$0.21 points, p=0.854), and neither differed significantly from cuisine-filtered CBF (p=0.093 and p=0.189). The hybrid's advantage over cuisine-filtered popularity (+2.30 points) was not significant (p=0.120). The cuisine filter improved CBF by 5.29 points (p\textless{}0.001) and the hybrid by 2.92 points (p=0.002); for CF the gain of 1.33 points was not significant (p=0.058). The p-values quoted here are uncorrected. The same three comparisons are significant with and without a Bonferroni adjustment for the eight comparisons: the cuisine effects for CBF and the hybrid and the hybrid's advantage over random (adjusted p\textless{}0.001, p=0.014 and p\textless{}0.001; Table 4). Effect sizes were small (|d| $\leq$ 0.21) except for the cuisine effect on CBF (d=0.46) and the comparison with random (d=1.09).

\begin{center}
\begin{minipage}{\linewidth}
\captionof{table}{Paired t-tests on per-user F1@10 (102 users). Differences are in percentage points (first minus second model). p is uncorrected; Bonferroni p multiplies each p by 8, the number of comparisons, with a maximum of 1.}\label{tab:4}
\small
\setlength{\tabcolsep}{3pt}
\renewcommand{\arraystretch}{1.16}
\begin{tabular}{@{}>{\raggedright\arraybackslash}>{\raggedright\arraybackslash}p{.20\linewidth}>{\raggedright\arraybackslash}p{.23\linewidth}rrrrr@{}}
\toprule
\textbf{First model} & \textbf{Second model} & \textbf{Difference} & \textbf{t} & \textbf{p} & \textbf{Bonferroni p} & \textbf{Cohen's d} \\
\midrule
Hybrid, cuisine & Collaborative, cuisine & $-$0.21 & $-$0.18 & 0.854 & 1.000 & $-$0.01 \\
Hybrid, cuisine & Content-based, cuisine & +1.76 & 1.70 & 0.093 & 0.743 & 0.12 \\
Collaborative, cuisine & Content-based, cuisine & +1.97 & 1.32 & 0.189 & 1.000 & 0.13 \\
Content-based, cuisine & Content-based, cross-cuisine & +5.29 & 5.13 & \textless{}0.001 & \textless{}0.001 & 0.46 \\
Collaborative, cuisine & Collaborative, cross-cuisine & +1.33 & 1.92 & 0.058 & 0.466 & 0.09 \\
Hybrid, cuisine & Hybrid, cross-cuisine & +2.92 & 3.21 & 0.002 & 0.014 & 0.21 \\
Hybrid, cuisine & Popularity, cuisine & +2.30 & 1.57 & 0.120 & 0.961 & 0.16 \\
Hybrid, cuisine & Random & +12.28 & 7.86 & \textless{}0.001 & \textless{}0.001 & 1.09 \\
\bottomrule
\end{tabular}
\end{minipage}
\end{center}

Read as a component analysis, these comparisons show that fusing CF with CBF did not improve on CF alone and that the cuisine filter was the component with the clearest effect. Adaptive weighting was not tested separately: in the exploratory grid on the same split (101 users), fixed CBF weights from 0.3 to 0.7 gave F1@10 between 11.4\% and 13.2\% for the cuisine-filtered hybrid, against 12.8\% with adaptive weights. The cluster boost in CBF was not isolated.

\subsection{Nutrient table audit and correction}

Rebuilding the dish table exposed two systematic errors in the version used originally. First, FoodData Central reports amino acids in grams per 100 g \cite{ref19}, but the import code stored the number as milligrams, so all 172 measured USDA PHE values in the table were 1,000 times too low. Second, ingredients were looked up in USDA by free-text search before the PKU table was consulted: 351 of the 403 matched ingredients came from USDA, including 235 that had an exact entry in the PKU table. Free-text matching paired low-protein products with regular foods (low-protein flour with low-fat peanut flour, low-protein rice with low-calorie mayonnaise, low-protein pasta with marinara sauce) and ordinary ingredients with unrelated items (bell peppers with black pepper, oats with oat oil, roasted pumpkin with roasted pumpkin seeds).

Table 5 compares the two tables. In the corrected table, 383 ingredient entries come from the PKU table (287 by exact name and 96 through the reviewed mapping), 19 from reviewed USDA records with PHE converted to milligrams, and 3 have no reliable value. PHE was estimated from protein for 22 entries. Four entries of the PKU table itself were corrected, including caraway seeds, listed with 49 mg PHE and 1 g protein per gram. The released mapping flags 24 judgment calls for further review, for example garden eggs mapped to eggplant, oats treated as dry, and proxies for rice milk and baobab leaves.

\begin{center}
\begin{minipage}{\linewidth}
\captionof{table}{Nutrient table used originally and corrected table.}\label{tab:5}
\small
\setlength{\tabcolsep}{5pt}
\renewcommand{\arraystretch}{1.16}
\begin{tabularx}{\linewidth}{@{}Xrr@{}}
\toprule
\textbf{Measure} & \textbf{Original} & \textbf{Corrected} \\
\midrule
Ingredient entries from the PKU table & 52 & 383 \\
Ingredient entries from USDA FoodData Central & 351 & 19 \\
Zero-protein items or documented values & -- & 8 \\
Ingredients without a value & 9 & 3 \\
Measured USDA PHE values stored in grams & 172 & 0 \\
Dishes with complete nutrient data & 623 & 634 \\
Median dish PHE (mg per 100 g) & 17.0 & 44.6 \\
Median dish PHE per gram of protein (mg) & 24.0 & 34.5 \\
Dishes with 0 mg PHE & 36 & 0 \\
Dishes with less than 1 mg PHE per gram of protein & 157 & 0 \\
\bottomrule
\end{tabularx}
\end{minipage}
\end{center}

The corrected column counts 413 entries for 412 names because ``pepper'' is resolved by weight (black pepper up to 5 g, sweet pepper above).

At the dish level (Figure 4A), the median PHE rose from 17.0 to 44.6 mg per 100 g. PHE rose more than twofold for 357 dishes (more than tenfold for 218) and fell more than twofold for 46. In the 28 dishes made with low-protein products, median protein fell from 2.5 to 1.0 g per 100 g; ugali, for example, went from 0.5 mg PHE and 11.0 g protein per 100 g to 4.6 mg and 0.4 g. A third, smaller problem was in the portion check itself: when a portion was clipped at a PHE or protein bound, floating-point rounding could push the recomputed amount just past the bound and reject a feasible dish. Allowing a relative tolerance of $10^{-9}$ changes the feasible share by up to 5.5 percentage points for a profile.

\begin{center}
\begin{minipage}{\linewidth}
\centering
\includegraphics[width=.89\linewidth]{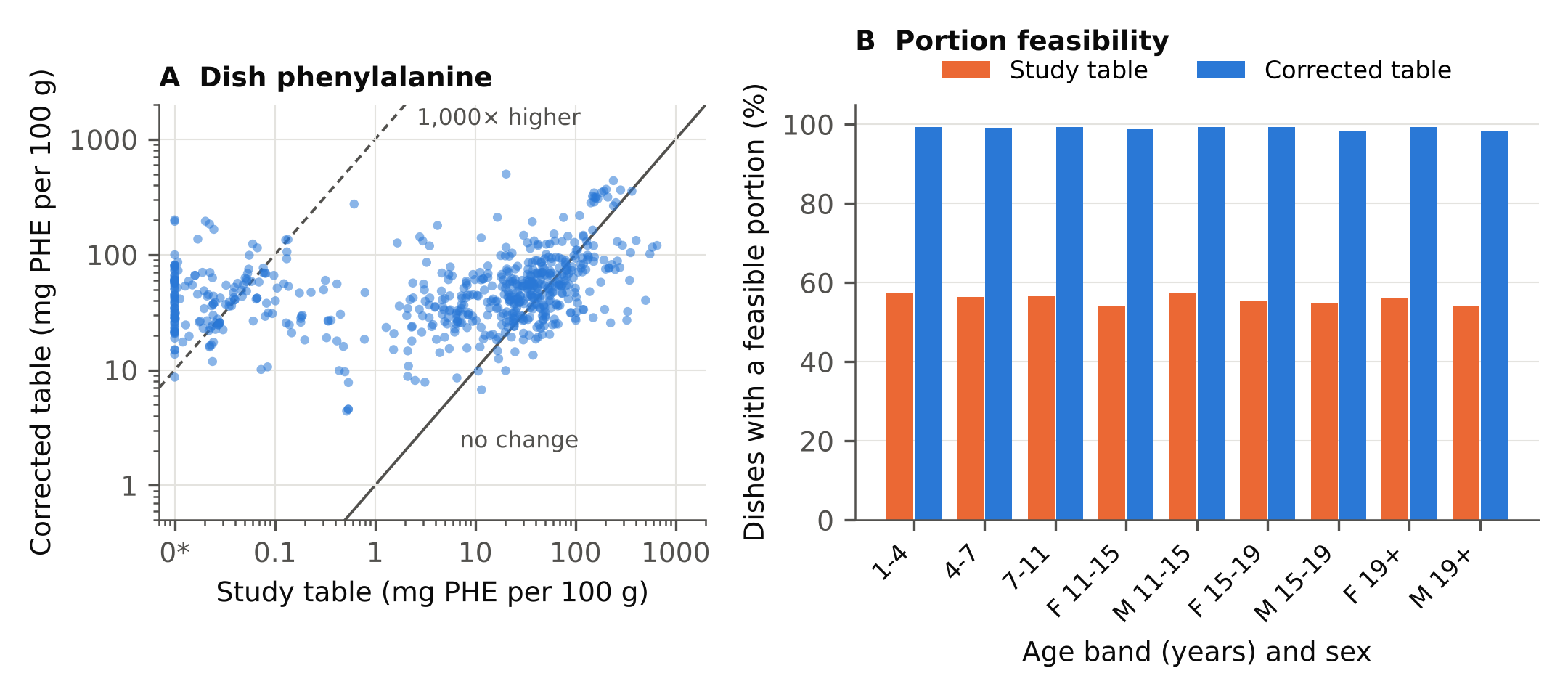}
\captionof{figure}{Effect of the nutrient table correction. (A) PHE per 100 g of each dish in the table used originally and in the corrected table (log scales; 0* marks the 36 dishes with 0 mg PHE in the original table). Points on the dashed line are 1,000 times higher after correction. (B) Share of the 638 dishes that have a feasible portion for each age band and sex, original table with the original check and corrected table with the corrected check.}\label{fig:4}
\end{minipage}
\end{center}

\subsection{Portion feasibility of the catalog}

Table 6 and Figure 4B show, for each age band and sex, how many dishes have a feasible portion. With the table used originally, 54--57\% of dishes were feasible, and almost every failure was a dish whose PHE, after the unit error, was so low that even 500 g could not reach the per-meal PHE floor. With the corrected table and check, 98.3--99.4\% of dishes were feasible for every band; without the per-meal PHE floor, 99.8--100\% were. The few dishes that remain infeasible are very-low-protein staples, such as ugali and fufu made with low-protein flour, whose PHE is too low to reach the floor. These foods are central to PKU diets and are infeasible under this rule only because one meal is expected to supply part of the daily PHE minimum.

\begin{center}
\begin{minipage}{\linewidth}
\captionof{table}{Daily limits (Ross protocol, Table 1-1) and share of the 638 dishes with a feasible per-meal portion.}\label{tab:6}
\small
\setlength{\tabcolsep}{3pt}
\renewcommand{\arraystretch}{1.16}
\begin{tabular}{@{}>{\raggedright\arraybackslash}>{\raggedright\arraybackslash}p{.13\linewidth}>{\raggedright\arraybackslash}p{.12\linewidth}>{\raggedright\arraybackslash}p{.10\linewidth}>{\raggedright\arraybackslash}p{.11\linewidth}>{\raggedright\arraybackslash}p{.13\linewidth}>{\raggedright\arraybackslash}p{.13\linewidth}>{\raggedright\arraybackslash}p{.15\linewidth}@{}}
\toprule
\textbf{Age (years), sex} & \textbf{PHE (mg/day)} & \textbf{Protein (g/day)} & \textbf{Energy (kcal/day)} & \textbf{Feasible, original (\%)} & \textbf{Feasible, corrected (\%)} & \textbf{Median portion, corrected (g)} \\
\midrule
1--4 & 200--400 & 30 & 1300 & 57.4 & 99.4 & 257 \\
4--7 & 210--450 & 35 & 1700 & 56.4 & 99.2 & 301 \\
7--11 & 220--500 & 40 & 2400 & 56.6 & 99.4 & 350 \\
11--15, female & 250--750 & 50 & 2200 & 54.2 & 98.9 & 465 \\
11--15, male & 225--900 & 55 & 2700 & 57.4 & 99.4 & 500 \\
15--19, female & 230--700 & 55 & 2100 & 55.2 & 99.4 & 436 \\
15--19, male & 295--1100 & 65 & 2800 & 54.7 & 98.3 & 500 \\
$\geq$19, female & 220--700 & 60 & 2100 & 56.0 & 99.4 & 436 \\
$\geq$19, male & 290--1200 & 70 & 2900 & 54.2 & 98.4 & 500 \\
\bottomrule
\end{tabular}
\end{minipage}
\end{center}

Because almost every dish passes, the check mainly sets the portion size. Suggested portions were large: the median was 257 g for ages 1--4 and reached the 500 g cap for males from 11 years, because portions target one third of daily energy and most dishes in this catalog have low energy density. A real meal combines several dishes with medical formula, which the per-meal check does not model.

The evaluation pipeline also generated exploratory preference--feasibility measures using the original nutrient table. Because that table contained the phenylalanine unit error, these measures are not valid estimates based on the corrected nutrient data and are not reported as study findings. Corrected preference--feasibility measures have not yet been computed.

\subsection{Illustrative case studies}

Four daily plans from the meal planner show how its rules behave across ages (Table 7). Cases 1 and 2, a newborn and a 10-month-old infant, are built around PHE-free medical formula with breast milk, and Case 2 adds complementary foods. Cases 3 and 4, a school-age child and an adult, combine catalog dishes with medical formula. All four plans meet the PHE, protein and energy ranges for their profile; Case 2 reaches its upper PHE limit. A certified PKU clinical specialist on the study team (RN) reviewed the plans and judged them consistent with routine PKU dietary management. Because the reviewer is a co-author, this is an expert plausibility check, not independent clinical validation. As a cross-check, the food portions of Cases 3 and 4 recomputed with the corrected offline table contain 432 mg PHE (the same as the planner's total) and 491 mg PHE (planner: 393 mg), both within the prescribed ranges; the planner resolves ingredient names with its own search, so its totals can differ from those of the offline table.

\begin{center}
\begin{minipage}{\linewidth}
\captionof{table}{Illustrative daily plans from the rule-based meal planner. Profiles are illustrative: baseline blood PHE values are hypothetical and no patient data were used. Phenex-1 and Phenex-2 are PHE-free medical foods.}\label{tab:7}
\small
\setlength{\tabcolsep}{3pt}
\renewcommand{\arraystretch}{1.16}
\begin{tabular}{@{}>{\raggedright\arraybackslash}>{\raggedright\arraybackslash}p{.16\linewidth}>{\raggedright\arraybackslash}p{.18\linewidth}>{\raggedright\arraybackslash}p{.39\linewidth}>{\raggedright\arraybackslash}p{.21\linewidth}@{}}
\toprule
\textbf{Profile} & \textbf{Daily requirements} & \textbf{Plan} & \textbf{Totals and status} \\
\midrule
Case 1: newborn (10 days), 4.5 kg; baseline PHE 6 mg/dL (elevated) & PHE 88--245 mg; protein 12.2 g; energy 333--505 kcal & Phase 1 (24 h PHE deletion): Phenex-1 only (81.7 g powder + 560 mL water). Phase 2 (maintenance): breast milk (500 mL) + Phenex-1 (45.3 g) & Phase 1: 0 mg PHE. Phase 2: 200 mg PHE; 12.2 g protein; 500 kcal. All constraints met. \\
Case 2: infant (10 months), 8.5 kg; baseline PHE 6 mg/dL & PHE 85--298 mg; protein 25.5 g; energy 680--1148 kcal & Phase 1: Phenex-1 only (170 g powder). Phase 2: breast milk (486 mL) + Phenex-1 (123.3 g); complementary foods: banana, zucchini, broccoli, squash & 298 mg PHE (at the upper limit); 25.5 g protein; 1008 kcal. Constraints met. \\
Case 3: child (8 years), 23 kg, BMI 14.0; baseline PHE 8 mg/dL & PHE 220--500 mg; protein 40 g; energy 1650--3300 kcal & Phenex-2 (80.0 g). Breakfast: cinnamon roasted pears (261 g); lunch: bulgur-free tabbouleh (292 g); dinner: low-protein pasta with olive oil and basil (297 g); snack: artichoke and lemon salad (180 g) & 432 mg PHE; 40 g protein; 1996 kcal. All constraints met. \\
Case 4: adult (24 years), 67 kg; baseline PHE 15 mg/dL (elevated) & PHE 220--700 mg; protein 60 g; energy 1400--2500 kcal & Phenex-2 (154.2 g). Breakfast: risotto al limone (150 g); lunch: broccoli saltati (250 g); dinner: patate al forno (270 g); snack: insalata di cetrioli e menta (150 g) & 393 mg PHE; 60 g protein; 1516 kcal. All constraints met. \\
\bottomrule
\end{tabular}
\end{minipage}
\end{center}

\section{Discussion}

\subsection{Preference models}

Personalized models ranked liked dishes far above chance, and the cuisine filter was the component with the clearest effect. Cuisine familiarity may also matter in practice, because people are more likely to prepare foods that fit their culinary habits and the ingredients available to them \cite{ref22,ref23}. The hybrid matched CF but did not improve on it, and it did not significantly beat a cuisine-filtered popularity baseline. In this data set, the extra complexity of the hybrid is therefore not justified by accuracy. Its intended advantage, keeping content-based scores available for users with few ratings, needs a cold-start evaluation that this data set, with a mean of 31.3 ratings per user, was not designed to provide. Absolute F1@10 values are modest, as is common with sparse ratings, and are consistent with ranges reported for comparable food recommenders \cite{ref15}.

\subsection{What the portion check contributes}

The portion analysis changes how the safety layer should be read. With verified nutrient data, nearly every dish in this PKU-adapted catalog can be served in some portion that fits one meal's share of the daily limits. A per-meal check therefore excludes very few dishes; what it contributes is a portion size. Safety in PKU is a property of the whole day, in which several dishes, medical formula and snacks together must stay within a daily PHE range, so a useful recommender has to plan or track daily totals, as the meal planner does for the illustrative cases. Applying the per-meal check as a filter before ranking would remove at most 11 of the 638 dishes for any band (1.7\%), so it would probably change the accuracy results little; we did not test this.

The audit also shows how easily nutrient errors enter such systems unnoticed. A unit mismatch between a data source and the code made every measured USDA PHE value 1,000 times too small, and the affected dishes looked implausibly safe, or, under a rule with a PHE floor, implausibly infeasible, without any error being raised. Free-text matching paired low-protein products, which are central to PKU diets, with regular foods that have far more protein. Simple checks would have caught both: PHE per gram of protein should be plausible for food, low-protein products should be low in protein, and a nutrient table compiled for PKU should be consulted before a general database. We release the mapping, the review flags and both versions of the table so that the corrections can be checked.

\subsection{Limitations}

This is an offline, algorithmic study. Ratings came from volunteers recruited from a university community rather than from people with PKU, whose tastes may differ, and the daily limits assigned from their age and sex are hypothetical. The limits are planning values from one published protocol \cite{ref18}; individual prescriptions are set by metabolic teams and adjusted to blood PHE monitoring \cite{ref3,ref7}. The portion check covers one meal at a time with a fixed meal share; it does not model daily totals, the protein supplied by medical formula, or energy adequacy. The public repository includes a synthetic ratings fixture, so running its pipeline does not reproduce the participant-based results reported here. Recomputing preference--feasibility measures with the corrected nutrient table would require access to the participant ratings, subject to applicable consent and data-protection requirements. The nutrient values combine a protocol-based table with entries added by the team and a small number of USDA records and proxies, 24 judgment calls and the 3 ingredients without a value remain flagged for review, and the table has not been validated as a clinical database.

The cuisine-filter gains need a caveat. Participants rated dishes mainly from cuisines they had chosen, so liked test dishes are concentrated in those cuisines, while dishes from other cuisines are mostly unrated and count as misses. Part of the measured gain may therefore reflect the rating design rather than preference alone; the cross-cuisine popularity baseline scoring no better than random is consistent with this. Future studies should collect ratings on dishes sampled from all cuisines. Candidate dishes were limited to those with at least one rating in the data set, including test ratings, which raises absolute precision slightly for every model. The exploratory grid over list lengths and hybrid weights used the held-out split and is descriptive only. A rating of 0 did not necessarily indicate dislike: it meant ``no opinion/not sure'' in the final form and ``never tried'' in an earlier form. Grouping these ratings with non-positive responses may have affected the recommendation metrics. We did not perform a sensitivity analysis treating 0 ratings as missing. Finally, the case-study plans were reviewed by a specialist on the study team, and the ratings were collected without prior ethics review (Section 2.8). Work with people who have PKU will require ethics approval, real prescriptions, and evaluation of complete daily plans.

\section{Conclusions}

We compared preference models for a PKU-adapted catalog of 638 dishes using 3,193 ratings from 102 users, and checked every dish against a per-meal share of the daily limits recommended for each age band and sex. Collaborative and hybrid models with a cuisine filter ranked liked dishes far above chance, the hybrid added no accuracy over collaborative filtering, and the cuisine filter gave the clearest gains. Auditing the nutrient table found two systematic errors, PHE values imported in the wrong unit and low-protein products matched to regular foods, which had made almost half of the catalog appear infeasible. With corrected data, 98--99\% of dishes can be portioned to fit a meal for every age band and sex, so a per-meal check mainly sets portion size, and safety has to be assessed on daily plans. For food recommenders in therapeutic diets, checking nutrient data at the level of units and matches is as important as the choice of recommendation model.

\section*{Statements and Declarations}

\textbf{Funding.} This research was partially supported by the IST Fellowship at Kean University.

\textbf{Competing interests.} The authors declare no competing interests.

\textbf{Ethics approval.} The study was not submitted to or reviewed by an institutional review board or ethics committee before data collection. All participants were adults. The study collected food ratings and self-reported demographic and body measurements; it did not ask about health conditions or involve an intervention.

\textbf{Consent to participate.} All participants were at least 18 years old and agreed to an on-screen consent page before rating. The page described the study, listed the data to be collected, and stated that participation was voluntary and personal identifiers would not be shared externally. Names and email addresses were requested on the following page but were not listed on the consent page; they were used only to link ratings during data preparation and were excluded from analysis.

\textbf{Consent for publication.} Not applicable.

\textbf{Data availability.} The dish catalog, recipes, nutrient tables, ingredient mapping with review flags, and catalog-level feasibility results are available at \url{https://github.com/mardhiat/PKU_RECOMMENDER_APP}. Participant-level ratings are not publicly available because participants did not consent to public release. De-identified ratings may be requested from the corresponding author, subject to applicable consent and data-protection requirements.

\textbf{Code availability.} The repository contains the meal-planning and evaluation code. Its public pipeline uses synthetic ratings and does not reproduce the reported participant-based results; those results require the restricted participant ratings.

\textbf{Author contributions.} MA conceived the study, developed the methodology, implemented the system and wrote the manuscript. MAJ contributed to data collection and analysis. YN supervised the research and contributed to methodological design. RN provided clinical domain expertise and reviewed the dietary limits and the case-study plans. All authors reviewed and approved the final manuscript.

\textbf{Abbreviations.} CBF, content-based filtering; CF, collaborative filtering; PHE, phenylalanine; PKU, phenylketonuria; TF-IDF, term frequency--inverse document frequency.


\begin{thebibliography}{99}
\small\interlinepenalty=10000\setlength{\itemsep}{3pt}\setlength{\parskip}{0pt}
\bibitem{ref1} Stone WL, Basit H, Los E. Phenylketonuria. In: StatPearls [Internet]. Treasure Island, FL: StatPearls Publishing; 2023. Available from: \url{https://www.ncbi.nlm.nih.gov/books/NBK535378/}

\bibitem{ref2} MedlinePlus Genetics. Phenylketonuria. U.S. National Library of Medicine; 2023. Available from: \url{https://medlineplus.gov/genetics/condition/phenylketonuria/}

\bibitem{ref3} van Wegberg AMJ, MacDonald A, Ahring K, et al. The complete European guidelines on phenylketonuria: diagnosis and treatment. Orphanet J Rare Dis. 2017;12(1):162. \url{https://doi.org/10.1186/s13023-017-0685-2}

\bibitem{ref4} Genetic Metabolic Dietitians International (GMDI). Nutrition management guideline for phenylketonuria (PKU); 2020. Available from: \url{https://gmdi.org/Resources/Nutrition-Guidelines/Phenylketonuria-PKU}

\bibitem{ref5} Acosta PB, Matalon KM. Nutrition management of patients with inherited disorders of aromatic amino acid metabolism. In: Acosta PB, editor. Nutrition Management of Patients with Inherited Metabolic Disorders. Sudbury, MA: Jones and Bartlett Learning; 2010. p. 119-127.

\bibitem{ref6} MacDonald A, Gokmen-Ozel H, van Rijn M, Burgard P. The reality of dietary compliance in the management of phenylketonuria. J Inherit Metab Dis. 2010;33(6):665-670. \url{https://doi.org/10.1007/s10545-010-9073-y}

\bibitem{ref7} Singh RH, Rohr F, Frazier D, et al. Recommendations for the nutrition management of phenylalanine hydroxylase deficiency. Genet Med. 2014;16(2):121-131. \url{https://doi.org/10.1038/gim.2013.179}

\bibitem{ref8} Evans S, Ashmore C, Daly A, et al. Efficacy of a new low-protein multimedia diet app for PKU. Nutrients. 2022;14(11):2182. \url{https://doi.org/10.3390/nu14112182}

\bibitem{ref9} ten Hoedt AE, Hollak CEM, Boelen CCA, et al. ``MY PKU'': increasing self-management in patients with phenylketonuria. A randomized controlled trial. Orphanet J Rare Dis. 2011;6:48. \url{https://doi.org/10.1186/1750-1172-6-48}

\bibitem{ref10} Ricci F, Rokach L, Shapira B. Recommender systems: introduction and challenges. In: Recommender Systems Handbook. 2nd ed. Boston, MA: Springer; 2015. p. 1-34. \url{https://doi.org/10.1007/978-1-4899-7637-6_1}

\bibitem{ref11} Freyne J, Berkovsky S. Intelligent food planning: personalized recipe recommendation. In: Proc 15th Int Conf Intelligent User Interfaces (IUI); 2010; Hong Kong. p. 321-324. \url{https://doi.org/10.1145/1719970.1720021}

\bibitem{ref12} Teng CY, Lin YR, Adamic LA. Recipe recommendation using ingredient networks. In: Proc 3rd Annu ACM Web Science Conf (WebSci'12); 2012; Evanston, IL. p. 298-307. \url{https://doi.org/10.1145/2380718.2380757}

\bibitem{ref13} Koren Y, Bell R, Volinsky C. Matrix factorization techniques for recommender systems. Computer. 2009;42(8):30-37. \url{https://doi.org/10.1109/MC.2009.263}

\bibitem{ref14} Pecune F, Callebert L, Marsella S. A recommender system for healthy and personalized recipes recommendations. In: Proc Health Recommender Systems Workshop (HealthRecSys) at ACM RecSys 2020. CEUR Workshop Proceedings. 2020;2684:15-20.

\bibitem{ref15} Rostami M, Farrahi V, Ahmadian S, Jalali SMJ, Oussalah M. A novel healthy and time-aware food recommender system using attributed community detection. Expert Syst Appl. 2023;221:119719. \url{https://doi.org/10.1016/j.eswa.2023.119719}

\bibitem{ref16} Tran TNT, Atas M, Felfernig A, Stettinger M. An overview of recommender systems in the healthy food domain. J Intell Inf Syst. 2018;50(3):501-526. \url{https://doi.org/10.1007/s10844-017-0469-0}

\bibitem{ref17} Aliasgari M, Li H, Zhang Y, Nejatbakhsh Y, Nejatbakhsh R. Recommending healthy food for phenylketonuria with collaborative and content-based filtering. In: 2024 IEEE International Conference on E-health Networking, Application \& Services (HealthCom); 2024 Nov 18-20; Nara, Japan. IEEE; 2024. p. 1-7. \url{https://doi.org/10.1109/HEALTHCOM60970.2024.10880815}

\bibitem{ref18} Ross Products Division. Protocol 1---Phenylketonuria (PKU): nutrition support of infants, children, and adults with PHENEX-1 and PHENEX-2 amino acid-modified medical foods. Columbus, OH: Ross Products Division, Abbott Laboratories; 2001.

\bibitem{ref19} U.S. Department of Agriculture, Agricultural Research Service. FoodData Central. Beltsville, MD: USDA ARS; 2019. Available from: \url{https://fdc.nal.usda.gov/}

\bibitem{ref20} Salton G, Buckley C. Term-weighting approaches in automatic text retrieval. Inf Process Manag. 1988;24(5):513-523. \url{https://doi.org/10.1016/0306-4573(88)90021-0}

\bibitem{ref21} Shani G, Gunawardana A. Evaluating recommendation systems. In: Recommender Systems Handbook. Boston, MA: Springer; 2011. p. 257-297. \url{https://doi.org/10.1007/978-0-387-85820-3_8}

\bibitem{ref22} Ayala GX, Baquero B, Klinger S. A systematic review of the relationship between acculturation and diet among Latinos in the United States. J Am Diet Assoc. 2008;108(8):1330-1344. \url{https://doi.org/10.1016/j.jada.2008.05.009}

\bibitem{ref23} Satia JA, Patterson RE, Kristal AR, et al. Development of scales to measure dietary acculturation among Chinese-Americans and Chinese-Canadians. J Am Diet Assoc. 2001;101(5):548-553. \url{https://doi.org/10.1016/S0002-8223(01)00137-7}

\end{thebibliography}
\end{document}